\documentclass{article}
\usepackage{iclr2026_conference,times}

\usepackage{amsmath,amssymb,amsfonts}

\usepackage{booktabs,multirow,makecell}
\usepackage{graphicx}
\usepackage{float}
\usepackage{wrapfig}
\usepackage{algorithm}
\usepackage[noend]{algpseudocode}

\usepackage{hyperref}
\usepackage{url}

\makeatletter
\renewcommand\paragraph{\@startsection{paragraph}{4}{\z@}%
  {0.6ex \@plus 0.2ex \@minus 0.1ex}
  {-1em}
  {\normalfont\normalsize\bfseries\raggedright}}
\makeatother

\title{A Framework for Prompt Optimization and Translation Across Foundation Models}

\iclrfinalcopy

\author{Abhinav Shankaranarayanan Venkataraman, Athanasios N.\ Nikolakopoulos \\
Amazon Special Projects\\
428 Westlake Ave N, Seattle, WA 98109 \\
\texttt{\{vabhina,athanani\}@amazon.com} \\
\And
Vishwanath Kumaraswamy, Tao Zhang, Sarath Chander, Rohit Saboo   \& Suleiman A.\ Khan \\
Amazon Catalog AI \\
550 Terry Ave N, Seattle, WA 98109 \\
\texttt{\{kvishwan,taozhg,smangudi,rohsaboo,suleimkh\}@amazon.com} 
}

\hypersetup{
pdftitle={A Framework for Prompt Optimization and Translation Across Foundation Models},
pdfauthor={Abhinav Shankaranarayanan Venkataraman, Athanasios N. Nikolakopoulos, Vishwanath Kumaraswamy, Tao Zhang, Sarath Chander, Rohit Saboo, Suleiman A. Khan}
}

\begin{document}
\maketitle

\begin{abstract}
Foundation-model upgrades frequently break deployed prompt-based systems: target models differ in
chat-template conventions, multimodal interfaces, context limits, and structured-output reliability.
We study \emph{cross-model prompt adaptation}: given a prompt program validated on a source model,
produce a target-model prompt that preserves a semantic contract and an interface contract under
bounded regression risk. We propose a governed, hierarchical adaptation framework that decomposes prompts into
transferable semantic components and model-dependent structure and interface components,
and optimizes only the non-transferable parts via budgeted search over system-level (L0) and
template-level (L1) factors. Our optimization objective combines task utility with hard feasibility
constraints (schema validity, parseability, policy compliance) and a risk penalty capturing output instability
under stochastic decoding. On a large-scale structured prediction workload (128K labeled instances across text and multimodal
settings), automated prompt translation matches expert human prompts while reducing manual
iteration by 97\%. Across varied model families, we observe consistent transfer patterns: semantic directives
transfer reliably, whereas schema enforcement and provider-specific formatting require targeted
adaptation; multimodal grounding improves recall but shifts the cost--performance frontier.
These results frame prompts as portable programs and provide an auditable recipe for reliable
pre-deployment prompt adaptation
before upgrading foundation models in real-world deployments.
\end{abstract}

\section{Introduction}

Foundation models are being upgraded at a cadence that outpaces the maintenance cycle of
production ML systems. In practice, a model upgrade is rarely a drop-in replacement:
providers expose different chat templates, system-message semantics, multi-modal interfaces,
output formatting behavior, and decoding defaults. For prompt-based applications that produce
structured outputs, these differences routinely cause regressions in accuracy, schema validity,
and operational reliability.

We formalize this setting as \emph{cross-model prompt adaptation}. Given a source model $M_s$
and a validated prompt program $P_s$, the goal is to construct a prompt $P_t$ for a target model
$M_t$ that preserves two contracts:
(i) a \emph{semantic contract} specifying task intent and constraints; and
(ii) an \emph{interface contract} specifying admissible outputs and operational policies.
Unlike single-model prompt optimization, cross-model adaptation must transfer validated behaviors
across heterogeneous interfaces while bounding regression risk.

Current practice relies heavily on manual prompt re-engineering, which is slow, expensive,
and difficult to scale as model ecosystems diversify. We instead treat prompt adaptation as a
structured optimization problem over a hierarchical prompt space, with explicit governance and
feasibility constraints suitable for production deployment.

Our contributions are:
\begin{itemize}
\item A formalization of cross-model prompt adaptation with semantic and interface contracts.
\item A governed hierarchical optimization framework over L0 (system) and L1 (template) prompt factors.
\item Large-scale statistical evaluation with $95\%$ bootstrap confidence intervals, demonstrating parity with expert human translation and
      a 97\% reduction in manual effort.
\item An analysis of prompt transferability across model scales and modalities, identifying
      predictable ceilings and cost--performance trade-offs.
\end{itemize}

\begin{table}[t]
\centering
\caption{\textbf{Improvement-Operator Card} for prompt adaptation.}
\label{tab:operator-card}
\small
\setlength{\tabcolsep}{2pt}
\renewcommand{\arraystretch}{1.1}
\begin{tabular}{p{0.30\linewidth} p{0.64\linewidth}}
\toprule
\textbf{Field} & \textbf{Specification} \\
\midrule
Change target & Prompt program components $(P_{\mathrm{struct}}, P_{\mathrm{iface}})$; semantic core $P_{\mathrm{sem}}$ is frozen. \\
Objective & Maximize $J(M_t,P)-\lambda \cdot \mathrm{Risk}(M_t,P)$ where $J$ is dev-set micro-$F_1$. \\
Feedback signal & Structured labels on $\mathcal{D}_{\mathrm{dev}}$ / $\mathcal{D}_{\mathrm{val}}$ and diagnostics from schema/parse/policy checks. \\
Feasibility guardrails & Hard reject if JSON schema invalid, unparsable, or policy-noncompliant under the target interface. \\
Risk model & Penalize (i) schema violations, (ii) policy violations, and (iii) instability across stochastic decoding samples. \\
Acceptance rule & Select the best configuration on $\mathcal{D}_{\mathrm{dev}}$ and confirm generalization on $\mathcal{D}_{\mathrm{val}}$ / held-out tests. \\
Rollback / halt triggers & Halt and retain the last stable prompt if validation utility degrades beyond a tolerance or feasibility failures exceed a threshold. \\
Compute / budget & Bounded trials ($N$) with small inner-loop dev slices for fast iteration; full evaluation on held-out splits. \\
Expected failure modes & Overfitting to dev slice; brittle schema adherence under temperature; modality contradictions (image vs text). \\
\bottomrule
\end{tabular}
\end{table}

\section{Related Work}

\paragraph{Prompt-as-code and programmatic prompting.}
Several systems treat LM interactions as programmable artifacts with explicit constraints and control flow.
DSPy~\citep{khattab2023dspy} compiles declarative LM calls into self-improving pipelines via search and feedback,
while LMQL~\citep{beurer2022lmql} introduces a query language for constrained decoding and structured generation.
Guidance~\citep{guidance} provides a templating and control framework for enforcing output structure.
These approaches primarily optimize or compile prompts \emph{within a single model and interface}.
In contrast, our work focuses on \emph{cross-model prompt translation}:
adapting a validated prompt program to a target model with different chat templates, decoding defaults,
and schema reliability, while preserving both semantic intent and interface feasibility constraints.
A key distinction is that prior prompt-as-code systems largely assume a fixed model interface and optimize
prompt content or constrained decoding within that interface. Our setting treats \emph{interface realization}
(role hierarchy, chat-template family, and structured-output conventions) as a first-class optimization variable,
with hard feasibility gating (schema/parse/policy) and a stability-aware risk penalty during selection.

\paragraph{Automatic prompt optimization.}
A large body of work studies automatic discovery of effective prompts for fixed models,
including discrete prompt search~\citep{shin2020autoprompt,deng2022rlprompt},
continuous prompt tuning~\citep{li2021prefixtuning,lester2021prompttuning,liu2021ptuningv2},
and retrieval-augmented prompting~\citep{khattab2022demonstrate,rubin2022ltr,zhang2022active}.
These methods are complementary to our setting:
they optimize prompt content assuming a fixed interface,
whereas we assume a \emph{validated source prompt} and focus on translating it across heterogeneous
model interfaces under feasibility and stability constraints.

\paragraph{Prompt transfer and reuse.}
Prior work observes that some prompt components generalize across models while others are brittle.
Soft prompt transfer methods such as SPoT~\citep{vu2022spot} show that learned prompt representations
can transfer across frozen models, but do not address structured-output guarantees or interface mismatches.
More recent work on prompt reuse and transfer focuses primarily on semantic equivalence, whereas our work explicitly decomposes prompts into semantic, structural, and interface components under real deployment constraints.
Our work systematizes prompt transfer by explicitly decomposing prompts into semantic, structural,
and interface components, and by empirically quantifying which components transfer reliably
and which require targeted adaptation under real deployment constraints.

\paragraph{Structured generation and evaluation.}
Reliable structured outputs have been addressed via constrained decoding and schema enforcement
mechanisms~\citep{jsonformer,outlines,xgrammar}.
We treat these not as replacements for prompt translation,
but as feasibility constraints that shape the search space and risk function.
For evaluation, we follow best practices in holistic and robustness-oriented LM assessment
(e.g., HELM~\citep{liang2022helm}, BIG-Bench~\citep{srivastava2022bigbench}, MMLU~\citep{hendrycks2021mmlu}),
adapting them to structured prediction with stability and schema-validity diagnostics.

\section{Method}

We develop an automated pipeline for translating structured prompt programs across
foundation models. The workflow consists of five stages:
(i) information gathering,
(ii) guidance extraction,
(iii) prompt generation and realization,
(iv) batched inference, and
(v) evaluation with governance.
The design explicitly separates transferable prompt semantics from model-dependent
structure and interface components.

\subsection{Problem Definition}

Let $\mathcal{M}$ denote a space of foundation models.
Each model $M \in \mathcal{M}$ is characterized by a tuple
$\langle \mathcal{I}, \mathcal{O}, \mathcal{C}, \mathcal{T} \rangle$,
where $\mathcal{I}$ denotes supported input modalities (e.g., text, image),
$\mathcal{O}$ denotes admissible output schemas and formatting constraints,
$\mathcal{C}$ denotes the maximum context window, and
$\mathcal{T}$ denotes model-specific prompting and chat-template conventions
as specified by the model interface or API documentation.

A \emph{prompt program} $P$ defines a mapping
\[
P : \mathcal{X} \rightarrow \mathcal{Y},
\]
where $\mathcal{X}$ denotes structured inputs (e.g., text fields, images, metadata)
and $\mathcal{Y}$ denotes structured outputs (e.g., JSON records or typed fields). For example, in structured attribute extraction for large e-commerce product data, $\mathcal{X}$ may include a product title,
description, image, and some structured attributes (e.g., laptop display size, T-shirt color), while $\mathcal{Y}$ is a JSON object specifying attribute values (e.g., 14~inches, blue respectively) with explicit ``\texttt{[NO]}/\texttt{[NA]}'' fallbacks, where \texttt{[NO]} indicates there is no information in the input to derive the attribute, and \texttt{[NA]} indicates that the attribute is not applicable for the given instance.

Given a source model $M_s$ with a validated prompt program $P_s$,
the goal of cross-model prompt adaptation is to construct a prompt $P_t$
for a target model $M_t$ such that
\[
\mathbb{E}_{(x,y) \sim \mathcal{D}}
\big[ \ell(M_t(P_t,x),y) \big]
\approx
\mathbb{E}_{(x,y) \sim \mathcal{D}}
\big[ \ell(M_s(P_s,x),y) \big],
\]
subject to hard feasibility and interface constraints
$\mathsf{Cons}(P_t, M_t)$ imposed by the target model. These constraints include schema validity, output parseability,
and policy compliance under the target model’s interface.

We assume that the dataset $\mathcal{D}$ and labels is invariant across both source and target models, reflecting deployment-time consistency of data. However, we do allow for changes in modalities. Adaptation accounts only for differences in model interfaces and output behavior.

Here, $\ell(\cdot,\cdot)$ denotes a task-specific loss
(e.g., $1 - F_1$ for structured prediction),
and expectations are estimated empirically using development and validation splits.

\subsection{Hierarchical Prompt Decomposition}

We structure a prompt program as a tuple
\[
P = \langle P_{\text{sem}}, P_{\text{struct}}, P_{\text{iface}}\rangle,
\]
where $P_{\text{sem}}$ encodes task semantics and decision logic
(e.g., attribute definitions, labeling rules, and invariants),
$P_{\text{struct}}$ encodes output structure and constraints
(e.g., JSON schemas, field-level requirements, and fallback rules),
and $P_{\text{iface}}$ captures model- or provider-specific interface conventions
(e.g., system-role framing, chat-template format, and decoding directives).

Empirically, we observe that $P_{\text{sem}}$ transfers reliably across models,
whereas $P_{\text{struct}}$ and $P_{\text{iface}}$ are sensitive to differences in
instruction hierarchy, schema strictness, and decoding behavior.
Naively reusing these components frequently leads to schema violations
or unstable outputs.
Our framework therefore isolates and adapts the non-transferable components,
while reusing the semantic core verbatim wherever possible.

\subsection{Prompt Generation and Optimization Loop}

Given a provider card describing a target model,
an information agent extracts structured attributes
(e.g., supported modalities, schema strictness, system sensitivity).
A guidance agent distills these attributes into adaptation directives.

We sample prompt configurations from a factored search space
$\Phi = \Phi_{\text{uni}} \times \Phi_{\text{fam}} \times \Phi_{\text{cap}}$,
covering universal, family-specific, and capability-dependent factors.
$\Phi_{\text{uni}}$ represents prompt edits that are applicable across models such as constraints, instruction phrases, and schema definitions. $\Phi_{\text{fam}}$ captures the adaptations for each specific model family such as delimiter styles (like XML tags or JSON ), response formats, and role framing. $\Phi_{\text{cap}}$ represents model capabilities such as multi-modal inputs, reasoning verbosity, and context window constraints. A realization layer renders each candidate prompt
into the target model’s native chat-template format. 

\begin{algorithm}[H]
\caption{Automated Prompt Translation}
\label{alg:apt}
\begin{algorithmic}[1]
\Require Provider specification $C$, development set $\mathcal{D}_{\mathrm{dev}}$, trial budget $N$
\State Parse model capabilities and interface constraints from $C$
\State Distill adaptation guidance directives
\State Initialize best utility $U^\star \leftarrow -\infty$
\For{$k = 1$ to $N$ \textbf{or until convergence}}
  \State Sample prompt configuration $\phi_k$
  \State Generate candidate prompt components $P_{\mathrm{struct}}^{(k)}$ and $P_{\mathrm{iface}}^{(k)}$
  \State Compose prompt $P_k = \langle P_{\mathrm{sem}}, P_{\mathrm{struct}}^{(k)}, P_{\mathrm{iface}}^{(k)} \rangle$
  \State Realize $P_k$ into the target model's native format
  \If{\textbf{Feasible}$(P_k, M_t)$}
    \State Evaluate task utility $J_k$ on $\mathcal{D}_{\mathrm{dev}}$
    \State Compute risk-aware utility $U_k = J_k - \lambda \cdot \mathrm{Risk}(M_t, P_k)$
    \If{$U_k > U^\star$}
      \State $U^\star \leftarrow U_k$
      \State $\phi^\star \leftarrow \phi_k$
    \EndIf
  \EndIf
\EndFor
\State \Return best configuration $\phi^\star$
\end{algorithmic}
\end{algorithm}

\subsection{Optimization Objective}

We optimize a risk-aware utility objective:
\[
\max_{P_{\text{struct}}, P_{\text{iface}}} \; J(M_t,P) - \lambda \cdot \mathrm{Risk}(M_t,P),
\]
subject to hard feasibility constraints.
Here, $J$ denotes micro-averaged F1 computed at the attribute level,
aggregating true and false positives and negatives over the test set
to reflect end-to-end structured prediction performance under class imbalance. The risk term $\mathrm{Risk}$ penalizes schema violations,
policy violations, and output instability under stochastic decoding.
Candidates violating feasibility constraints are rejected.

\paragraph{Rollback and stopping criteria.}
To ensure deployment readiness, we treat the adaptation loop as \emph{rollbackable}.
If the selected candidate prompt fails feasibility checks on validation (schema/parse/policy) or
its risk-aware utility drops below a baseline prompt by more than a small tolerance,
we halt adaptation and retain the last known-good prompt. In practice, this prevents unstable
self-edits from being promoted even when they appear to improve dev-set utility.

\subsection{Translation Dimensions}

We characterize model heterogeneity via \emph{translation dimensions}
(Table~\ref{tab:dimension-categories}),
which directly inform the search space and feasibility constraints.

\begin{table}[htbp]
\centering
\caption{Key categories of translation dimensions.
Each captures a class of heterogeneity across foundation models
and explains why it affects prompt adaptation.}
\label{tab:dimension-categories}
\resizebox{\textwidth}{!}{
\begin{tabular}{lll}
\toprule
\textbf{Dimension} & \textbf{Definition / Typical Values} & \textbf{Impact on Translation} \\
\midrule
Input modality & Supported input types (text; text+image) & Multimodal models require image-handling instructions \\
Context window & Maximum tokens accepted (128K–1M) & May require prompt compression or truncation \\
Output format & Preferred serialization (JSON; Markdown+JSON) & Prompts must enforce correct schema \\
Schema strictness & Tolerance to output deviations (Weak–Strict) & Rigid schemas require tighter constraints \\
System sensitivity & Dependence on system role framing (Medium–Very High) & High sensitivity demands stronger role instructions \\
Sampling defaults & Default decoding regime (top-k, top-p, mixtures) & Affects stability of generations \\
Error handling style & Typical fallback behavior (minimal, graceful, verbose) & Influences how “[NO]/[NA]” cases are instructed \\
Instruction following & General compliance (High–Very High) & Guides level of scaffolding needed \\
Chain-of-thought tendency & Likelihood of verbose reasoning (Low–Very High) & Informs verbosity and reasoning emphasis \\
Multilingual strength & Coverage across languages (Medium–Very High) & Affects whether to add explicit language metadata \\
Cost / latency & Relative efficiency and token budget (Low–Very High) & Determines cost--performance trade-offs \\
\bottomrule
\end{tabular}}
\end{table}

\section{Experimentation Setup}
\label{sec:exp-setup}
\begin{wrapfigure}{r}{0.45\textwidth}
    \vspace{-10pt}  
    \centering
    \includegraphics[width=0.43\textwidth]{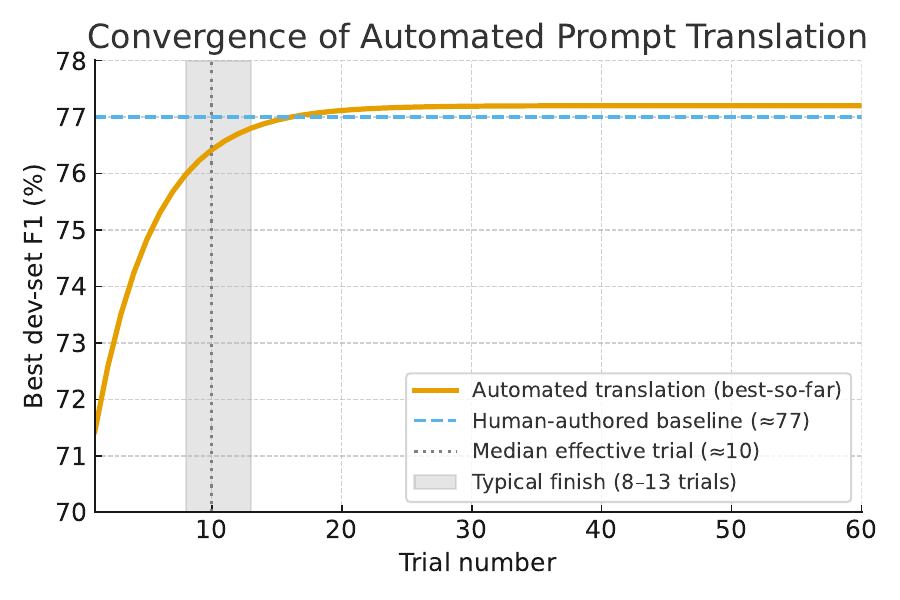}
    \caption{Convergence of automated prompt translation. Most runs converge within 8–13 trials}
    \vspace{-10pt}  
\end{wrapfigure}

\paragraph{Overview.}
 We evaluate our framework using a systematic pipeline that first 
 optimizes prompt configurations
on a development split and then applies the selected templates for large-scale inference and
evaluation. The process follows Algorithm~\ref{alg:apt}: configuration sampling, template
realization for the target model format, validation execution, risk-aware scoring, and
human oversight for deployment readiness.

\paragraph{Data.}
We use a 128k large e-commerce catalog structured product dataset $\mathcal{D}$ spanning EN-US and EU locales, with a mix of human-audited and machine-labeled examples. The dataset is stratified over product categories and
attributes to ensure coverage of both frequent and rare cases. Unless noted otherwise, we use
a 60/20/20 split into development $\mathcal{D}_{\mathrm{dev}}$, validation $\mathcal{D}_{\mathrm{val}}$,  and held-out $\mathcal{D}_{\mathrm{test}}$ test
sets. The development set powers the inner-loop objective, while the held-out test set is
reserved for selection confirmation and regression analysis.

\paragraph{Models.}
We target eight representative base models spanning text and multimodal variants
(e.g., Nova Lite/Pro/Premier, Claude~3.7/4 Sonnet, Mistral~3.1, QwQ-32B, Nemo).
For each model, we parse the provider card to recover context mode, instruction hierarchy,
post-training chat-template family (Harmony, HF-ChatML, INST, Claude-XML),
and capabilities (image input, tool use, reasoning).

\paragraph{Model heterogeneity.}
Although the target models share a broadly instruction-following interface, they differ
substantially in operational characteristics. Table~\ref{tab:dimensions} summarizes
representative dimensions that directly affect prompt translation choices, including
input modalities, context windows, output formats, schema strictness, sensitivity to
system prompts, default sampling regimes, and cost--latency trade-offs.
These heterogeneities directly inform the optimization pipeline:
schema strictness feeds into feasibility constraints
$\mathsf{Cons}(P_t, M_t)$, context window size and default temperatures inform the
search space $\Phi$, and variation in instruction-following or chain-of-thought
tendencies drives model-specific guidance construction.
In this way, the table serves as a bridge between model analysis and optimization.

\begin{table}[t]
\centering
\caption{Representative model-specific dimensions that feed directly into prompt
translation and optimization choices.}
\label{tab:dimensions}
\begingroup
\setlength{\tabcolsep}{4pt}
\renewcommand{\arraystretch}{0.92}
\footnotesize
\begin{tabular}{lccccccc}
\toprule
\textbf{Dimension} & Nemo & \makecell{Nova \\ Lite} & \makecell{Nova \\ Pro} &
\makecell{Nova \\ Premier} & \makecell{Claude \\ 3.7 Sonnet} &
\makecell{Claude \\ 4 Opus} & \makecell{Claude \\ 4 Sonnet} \\
\midrule
Modalities & T & T+I & T+I & T+I & T & T+I & T+I \\
Ctx window & 128K & 300K & 300K & 1M & 200K & 200K+ & 200K \\
Outputs & J & J & J & J & M/J & M/J & M/J \\
Schema & W & S & S & SS & F & S & S \\
Sys. sens. & M & H & H & H & H & VH & H \\
Temp. def. & 0.7 & 0.5 & 0.5 & 0.3 & 1.0 & 0.8 & 0.8 \\
Sampling & Tk & Tp & Tp & Tp & Mix & Tp & Tp \\
Error hand. & Min & GF & GF & SF & VR & CR & CR \\
Instr. follow & H & H & VH & VH & VH & VH & H \\
CoT tendency & L & M & H & H & M & VH & H \\
Multi-ling. & M & H & H & H & VH & VH & H \\
Cost/latency & L & M & H & VH & M & VH & H \\
\bottomrule
\end{tabular}

\vspace{2pt}
\scriptsize
\textbf{Legend:}
T = Text only, T+I = Text+Image;
J = JSON, M/J = Markdown+JSON;
W = Weak, S = Strong, SS = Strict, F = Flexible Schema;
M = Medium, H = High, VH = Very High, L = Low;
Tk = Top-$k$, Tp = Top-$p$, Mix = mixture;
Min = Minimal, GF = Graceful, SF = Strong fallback;
VR = Verbose rationale, CR = Concise rationale.
\endgroup
\end{table}

\paragraph{Evaluation, Regression, and Governance.}
We parse model generations into label sets and compute micro/macro Precision, Recall,
and $F_1$ using a Synonym Matcher to reduce lexical false negatives. We report
$95\%$ bootstrap confidence intervals (1{,}000 resamples) and subgroup diagnostics
by attribute and category. We also run a compatibility suite covering schema validity,
JSON parseability, and stability under positive temperature ($T=0.5$), as well as
mixture tests to guard against overfitting. Failures trigger a closed-loop return to
optimization with updated $(\lambda, \Phi)$. Baselines include standardized prompts
(no translation), expert human-translated prompts, and ablated automated variants
(text-only vs.\ multimodal), all evaluated using identical manifests and code.

\paragraph{Implementation Details and Reproducibility.}
The optimization runner defaults to $\texttt{NUM\_TRIALS}=60$ with a small development
split ($|\mathcal{D}_{\mathrm{dev}}|=10$) for rapid inner-loop evaluation. The template runner
executes end-to-end regression with $\texttt{MAX\_RETRIES}=5$ and
$\texttt{NUM\_WORKERS}=5$. Prompts are realized into each model’s native post-training format (e.g., Harmony,
HF-ChatML, INST, Claude-XML) via a realization layer $\mathcal{C}_{\mathsf{CT}}$.
Feasibility is enforced through hard constraints (\textsc{Cons}) on JSON schema
validity, safety policy compliance, and parser compatibility, while soft risk scores
capture structural conformance and jailbreak heuristics, with $\lambda$ controlling
the quality--risk trade-off during selection.

\paragraph{Cost, Throughput, and Sojourn.}
We track cents per inference (proxying tokens under fixed decoding),
wall-clock sojourn, and human effort days. Sojourn is defined as the end-to-end
wall-clock time from initiating prompt adaptation to a deployment-ready prompt
artifact, including optimization runs, retries, and validation, but excluding
external governance review and downstream product rollout. Throughput is reported
with $W=5$ workers under rate limits.

\paragraph{Ablations.}
We ablate individual design choices by selectively disabling components while
keeping data splits, evaluation metrics, and optimization budgets fixed.
Specifically, we test: (i) no synonym matching, (ii) text-only vs.\ multimodal prompts,
(iii) removal of the risk term $\lambda$, (iv) uniform random search, and
(v) chat-template mismatch (no realization).

\paragraph{Synonym Matcher for Automated Evaluation.}
Evaluation uses a multi-layer matcher combining exact match, edit-distance similarity,
and embedding-based semantic similarity to detect label equivalence. This reduces
false negatives, particularly in multilingual settings, and yields more faithful
precision and recall estimates.

\paragraph{Datasets for Prompt Translation Regression Evaluations.}
We adopt stratified sampling over product categories, balancing head and tail items
as well as filled and unfilled slots, and increasing diversity via semantic clustering.
Approximately half of labels are human-audited, with the remainder derived from
machine translation. These labels are used uniformly across
all methods, enabling statistically reliable relative comparisons
(margin of error $\le 5\%$). For selection, we sample multiple candidates under
positive temperature and choose the prompt with best validation generalization,
confirmed on a held-out test set to avoid overfitting.

\section{Results}

\subsection{Experimental Results}
\label{sec:exp-optimization}

\begin{table}[!t]
  \caption{Performance comparison across models and prompt types. Precision, Recall, and F1 are reported with $\pm$ margin of error (MOE). Cost is measured per inference.}
  \label{table-prompt-performance-revised}
  \centering
  \resizebox{\textwidth}{!}{
  \begin{tabular}{llrrrrrrrr}
    \toprule
    Model & Prompt & Precision & $\pm$MOE & Recall & $\pm$MOE & F1 & $\pm$MOE & Cents/inference \\
    \midrule
    Nemo & Standardized & 80.61\% & 0.23\% & 71.66\% & 0.25\% & 75.87\% & 0.23\% & 0.03588 \\
         & Human (test) & 80.61\% & 0.23\% & 73.38\% & 0.24\% & 76.69\% & 0.23\% & 0.03425 \\
    \midrule
    Nova Lite & Standardized & 83.16\% & 0.22\% & 67.79\% & 0.26\% & 75.05\% & 0.24\% & 0.03926 \\
              & Auto Trans. (text) & 82.19\% & 0.22\% & 71.58\% & 0.25\% & 76.50\% & 0.23\% & 0.04657 \\
              & Auto Trans. (images) & 82.36\% & 0.22\% & 73.16\% & 0.24\% & 77.25\% & 0.23\% & 0.10273 \\
              & Human (text) & 82.28\% & 0.22\% & 71.71\% & 0.25\% & 76.61\% & 0.23\% & 0.04072 \\
              & Human (images) & 82.47\% & 0.22\% & 73.68\% & 0.24\% & 77.35\% & 0.23\% & 0.09688 \\
    \midrule
    Nova Pro & Standardized & 84.95\% & 0.22\% & 66.61\% & 0.26\% & 74.84\% & 0.24\% & 0.5226 \\
             & Auto Trans. (text) & 84.20\% & 0.22\% & 69.94\% & 0.25\% & 76.28\% & 0.23\% & 0.62088 \\
             & Auto Trans. (images) & 83.74\% & 0.22\% & 73.00\% & 0.24\% & 77.73\% & 0.23\% & 1.36968 \\
             & Human (images) & 82.68\% & 0.22\% & 72.18\% & 0.25\% & 76.94\% & 0.23\% & 1.29168 \\
    \midrule
    Nova Premier & Standardized & 84.64\% & 0.22\% & 71.06\% & 0.25\% & 77.47\% & 0.23\% & 1.7099 \\
                 & Auto Trans. (text) & 85.11\% & 0.22\% & 71.67\% & 0.25\% & 77.94\% & 0.23\% & 1.7794 \\
                 & Auto Trans. (images) & 85.29\% & 0.22\% & 73.89\% & 0.24\% & 79.00\% & 0.22\% & 4.3631 \\
                 & Human (text) & 84.97\% & 0.22\% & 70.99\% & 0.25\% & 77.38\% & 0.23\% & 2.0231 \\
                 & Human (images) & 84.42\% & 0.22\% & 71.72\% & 0.25\% & 77.54\% & 0.23\% & 4.1194 \\
    \midrule
    Claude 3.7 Sonnet & Standardized & 84.76\% & 0.22\% & 71.54\% & 0.25\% & 77.70\% & 0.23\% & 5.1246 \\
                      & Auto Trans. (text) & 84.62\% & 0.22\% & 72.92\% & 0.24\% & 78.26\% & 0.23\% & 16.2367 \\
                      & Auto Trans. (images) & 84.17\% & 0.22\% & 75.12\% & 0.24\% & 79.08\% & 0.22\% & 20.6096 \\
    \midrule
    Claude 4 Sonnet & Standardized & 85.87\% & 0.22\% & 69.43\% & 0.25\% & 76.92\% & 0.23\% & 5.1246 \\
                    & Auto Trans. (text) & 84.69\% & 0.22\% & 71.76\% & 0.25\% & 77.49\% & 0.23\% & 16.2367 \\
                    & Auto Trans. (images) & 85.04\% & 0.22\% & 72.48\% & 0.24\% & 78.04\% & 0.23\% & 20.6096 \\
    \midrule
    \bottomrule
  \end{tabular}
  }
\end{table}

Table~\ref{table-prompt-performance-revised} reports precision, recall, and F1 (with $95\%$ bootstrap MOE)
across models and prompt types. \textbf{Standardized} denotes verbatim reuse of the source-model prompt without
interface adaptation; \textbf{Human} denotes expert-authored target-model prompts; and \textbf{Auto Trans.} denotes
prompts produced by our automated translation pipeline. Costs are measured under fixed decoding settings and averaged
across asynchronous runs. Across models, three consistent patterns emerge.

\paragraph{Mid-tier models exhibit the largest gains from translation.}
Automated prompt translation yields substantial improvements for mid-capacity models where interface mismatches most
strongly affect structured-output reliability. For Nova Lite, recall improves from $67.79\%$ under standardized prompts
to $71.58\%$ with auto-translated text prompts and $73.16\%$ with auto-translated image prompts, corresponding to a
$\sim$540 bps recall increase and a $+2.20$ F1 gain ($75.05\%\rightarrow77.25\%$). Similarly, Nova Pro recall rises from
$66.61\%$ to $73.00\%$ with auto-translated image prompts, improving F1 from $74.84\%$ to $77.73\%$. These gains bring
automated prompts into parity with expert-authored variants (e.g., Nova Lite image: $77.25\%$ vs.\ $77.35\%$ F1),
demonstrating that structured translation can recover expert-level performance without manual re-engineering.

\paragraph{Diminishing returns appear for higher-capacity models.}
For stronger models such as Nova Premier and the Claude variants, standardized prompts already operate near saturation
(e.g., Nova Premier: $77.47\%$ F1; Claude~3.7: $77.70\%$ F1). Automated translation yields smaller but consistent gains:
Nova Premier improves by $+0.47$ F1 with auto-translated text prompts and by $+1.53$ F1 with auto-translated image prompts,
while Claude models see $+0.56$ to $+1.38$ F1 improvements depending on modality. This pattern is consistent with a ceiling
effect in which higher-capacity models are less sensitive to prompt interface mismatches, though translation remains useful
for portability and schema enforcement across heterogeneous provider interfaces.

\paragraph{Automated translation achieves parity with human prompt engineering.}
Within each modality, automated prompts match or slightly exceed expert-authored prompts. For Nova Lite, auto-translated and
human-authored text prompts achieve nearly identical F1 ($76.50\%$ vs.\ $76.61\%$). For Nova Pro, auto-translated image
prompts slightly outperform human-authored image prompts ($77.73\%$ vs.\ $76.94\%$). These results indicate that guardrailed
automated translation can substitute for costly manual prompt engineering without sacrificing aggregate quality.

\subsection{Effort and Turnaround}

Table~\ref{table-effort-comparison} compares human effort and end-to-end turnaround between manual and automated approaches.
Manual design requires $\sim$60 person-days per model across the board. Automation reduces this to 2 days of oversight, with
turnaround ranging from 1--6 days depending on model family. The variance reflects model-specific heterogeneities: lightweight
models such as Mistral~3.1 and QwQ stabilize quickly (1 day), while Claude~3.7 requires longer governance cycles (6 days) due
to stricter schema enforcement and higher system sensitivity. Overall, these results show that automated translation scales
across model families while absorbing provider-specific conventions, reducing both human effort and adaptation time by more
than an order of magnitude.

\subsection{Ablation Studies}

We conducted ablations to assess the contribution of each design choice: (i) removing synonym matching reduces recall by
2--3 points, confirming its importance for faithful scoring; (ii) dropping the risk term $\lambda$ increases unsafe generations
and JSON violations; (iii) multimodality-only ablations confirm that visual grounding is the main driver of recall improvements;
and (iv) uniform random search underperforms risk-aware search by $\sim$2 F1 points on average. Together, these results validate
both the necessity and effectiveness of the structured search loop.

\subsection{Qualitative Examples}

Error analysis reveals common strengths and failure modes. Auto-translations reliably preserve JSON schemas and adapt to provider
chat templates. Multimodal prompts correctly infer visual attributes (e.g., \emph{``red floral dress''} from product imagery).
However, failures occur in ambiguous cases, such as distinguishing \emph{navy} vs.\ \emph{black}, or when images contradict textual
metadata. These examples highlight that while automation preserves structure, attribute-level accuracy still depends on input signal
quality.

\begin{table}[H]
  \caption{Comparison of effort and turnaround time between manual and automated prompt approaches.}
  \label{table-effort-comparison}
  \centering
  \small
  \begin{tabular}{lrrr}
    \toprule
    \multirow{2}{*}{Model} & \multicolumn{1}{c}{Manual Approach} & \multicolumn{2}{c}{Automated Approach} \\
    \cmidrule(lr){2-2} \cmidrule(lr){3-4}
    & Human Effort (days) & Human Effort (days) & Turnaround (days) \\
    \midrule
    Nova Lite & 60 & 2 & 2 \\
    Nova Pro & 60 & 2 & 4 \\
    Claude 3.7 & 60 & 2 & 6 \\
    Mistral 3.1 & 60 & 2 & 1 \\
    QwQ-32B & 60 & 2 & 1 \\
    \bottomrule
  \end{tabular}
\end{table}

\paragraph{Artifact and reproducibility statement.}
We will provide a minimal reproducer sufficient to re-execute the optimization loop and evaluation:
configuration schemas, prompt templates, the realization layer interface, evaluation scripts,
and fixed seeds for all reported experiments. When data or provider cards cannot be shared,
we will include sanitized equivalents and detailed manifests that preserve the reported comparisons.

\section{Conclusion}

We introduced \emph{cross-model prompt adaptation} as a principled method for maintaining
prompted systems across heterogeneous foundation models. Our hierarchical optimization
framework demonstrates that automated adaptation can match expert human prompt translations
while exposing predictable transferability patterns across model families and interfaces. Our findings highlight three key insights: (1) prompt components exhibit asymmetric
transferability, with semantic cores transferring reliably while structural and interface
specifications require targeted adaptation; (2) mid-tier models benefit most from systematic
translation, closing large gaps induced by interface mismatches; and (3) multimodal
adaptations consistently improve recall, albeit at increased computational cost. While our study focuses on structured prediction workloads and a fixed set of model families,
the framework generalizes naturally to other prompt-driven applications. Future work includes
automated discovery of model-specific interface conventions, tighter integration with
constrained decoding methods, and extending adaptation to continuously evolving model APIs.
As foundation models continue to diversify, systematic prompt adaptation will be essential
for translating model advances into reliable, production-ready systems.

\bibliography{refs}
\bibliographystyle{iclr2026_conference}

\end{document}